\documentclass[letterpaper]{article} 
\usepackage{aaai2027}  
\usepackage[hyphens]{url}  
\usepackage{graphicx} 
\usepackage{natbib}  
\usepackage{caption} 
\usepackage{algorithm}
\usepackage{algorithmic}
\usepackage{multirow}
\usepackage{booktabs}
\usepackage{xcolor}
\usepackage{amsmath}
\usepackage{threeparttable}
\usepackage{amsfonts}
\usepackage{makecell} 

\usepackage{newfloat}
\usepackage{listings}
\DeclareCaptionStyle{ruled}{labelfont=normalfont,labelsep=colon,strut=off} 
\floatstyle{ruled}
\newfloat{listing}{tb}{lst}{}
\floatname{listing}{Listing}

\usepackage{booktabs}

\title{SpadeTS: Stable Pattern-Guided Delay Estimation for Multivariate Time Series Forecasting}
\author {
    Binqing Wu \textsuperscript{\rm 1}\equalcontrib,
    Wanghui Qiu \textsuperscript{\rm 1,\rm 2}\equalcontrib,
    Xinyi Fu \textsuperscript{\rm 1}\corresponding,
    Yu Cheng, \textsuperscript{\rm 1}
    Xiangfei Qiu \textsuperscript{\rm 2}\corresponding
}
\affiliations {
    \textsuperscript{\rm 1} Ant Group,
    \textsuperscript{\rm 2} East China Normal University\\
    \{wubinqing.wbq,qiuwanghui.qwh,fxy122992,cy122623\}@antgroup.com,
    xfqiu@stu.ecnu.edu.cn
}

\begin{document}

\maketitle

\begin{abstract}
Multivariate time series forecasting underpins applications ranging from traffic flow prediction and energy management to air quality monitoring. 
Accurate prediction requires modeling not only the strength of dependencies among variables, but also the delays at which these dependencies take effect. 
Existing methods, however, often estimate delay effects from instantaneous observations, overlooking the stable structures that govern how delays emerge and persist over time. 
To address this limitation, we propose \textbf{SpadeTS}, a stable pattern-guided delay estimation framework that models delay effects by explicitly incorporating inter-variable propagation structures and intra-variable periodicity. 
Specifically, we introduce two modules: a \textbf{Propagation Delay Graph}, which identifies sparse and pair-specific lags across variables and adaptively models their signed effects; and a \textbf{Periodic Delay Bias}, which partitions the input according to periodic structure and applies a learnable cyclic delay kernel to capture intra-variable delays from local temporal proximity and periodic recurrence. 
Comprehensive experiments on 10 datasets demonstrate the effectiveness of SpadeTS, showing an average MSE improvement of 10.44\% over the strongest baseline.
\end{abstract}

\begin{links}
    \link{Code}{https://github.com/w2obin/SpadeTS}
\end{links}

\section{Introduction}

Multivariate time series (MTS) forecasting is a fundamental yet challenging task with wide-ranging applications, e.g., traffic flow prediction \cite{lagllm}, energy demand forecasting \cite{mshllm}, and air quality monitoring \cite{airdde}. The difficulty arises from the need to jointly model intra-variable dependencies and inter-variable dependencies. 
The former describes the temporal evolution of each individual variable, while the latter indicates complex interactions among variables. Both are essential for capturing the complex dynamics. 

Existing methods, ranging from classical statistical and shallow learning models \cite{arima,var} to linear/MLP-based architectures \cite{dlinear,xlinear}, Transformers \cite{duet,qiu2026bridging}, and Graph Neural Networks (GNNs) \cite{crossgnn,msgnet}, have made substantial progress in addressing these two aspects. 
Intra-variable dependencies are typically captured by recurrent architectures \cite{iTrendRNN}, temporal convolutions \cite{timesnet}, and self-attention mechanisms \cite{mofo}, while inter-variable dependencies are modeled through statistical correlation measures \cite{weathergnn,lift}, attention mechanisms \cite{csformer,qiu2026dag}, and graph-based structures \cite{mtgnn,megacrn}. 
Despite their effectiveness, most existing methods primarily focus on estimating dependency strength, while paying limited attention to the lags at which dependencies take effect. 
In fact, delay effects are ubiquitous in real-world MTS: Changes in one variable may influence its own future values or affect other variables only after non-negligible lags. 
For example, in traffic networks, upstream congestion typically affects downstream sensors after a propagation delay \cite{stdde}.

To address this limitation, recent studies have begun to model delay effects. Some absorb delayed dependencies into hidden representations through graph-based temporal dynamics, memory modules, or localized cross-time fusion \cite{gncde,sthyer,megacrn,stsgcn,stfgcn}. Others explicitly estimate delays and use them to guide information propagation through mechanisms such as full-connected attentions, adaptive graph construction, and cross-correlation analysis \cite{traversenet,fcstgnn,pdformer,lift,millgnn}. However, these methods largely treat delays as observation-dependent quantities. In practice, delay effects also exhibit persistent structures. Within individual variables, they may vary systematically with periodic phases, whereas across variables, they often reflect relatively stable propagation processes over time.

These observations motivate us to explicitly incorporate stable structural patterns together with instantaneous observations for modeling delay effects. 
Realizing this idea poses two challenges. 
First, inter-variable propagation delays are heterogeneous in timing and polarity. The same source variable may affect different targets after markedly different lags. For example, pollutant emissions may take longer to affect a nearby station because of unfavorable wind conditions or terrain barriers, while reaching a farther station along the prevailing wind direction earlier. Delay effects may also differ in polarity, either amplifying or suppressing downstream variations depending on the underlying propagation dynamics. Therefore, such pair-specific delay effects cannot be adequately represented by a unified lag shared across variables. 
Second, intra-variable delays are shaped by proximity and periodicity. 
While delay effects often decay with temporal distance, periodic dynamics can create strong phase-aligned dependencies across distant timestamps. 
As a result, observations that share the same periodic phase may be more informative than temporally closer observations from different phases. 
For example, traffic flow at 8 AM on consecutive weekdays may be more strongly correlated than traffic flow at noon on the same day, even though the latter is closer in time but belongs to a different daily phase.

To this end, we introduce SpadeTS, a stable pattern-guided delay estimation method for multivariate time series forecasting. 
Unlike existing methods that infer lags mainly from instantaneous observations, SpadeTS explicitly incorporates stable structural patterns, including propagation paths and periodicity, to model delay effects in inter-variable and intra-variable dependencies. 
The main contributions are summarized as follows:
\begin{itemize}
    \item We introduce a \textbf{Propagation Delay Graph} to model inter-variable delays. It uses variable grouping and correlation-based selection to identify sparse lags, and attentive graph learning to capture their time-varying and signed effects. This design can efficiently characterize pair-specific delay effects in timing and polarity.
    \item We introduce a \textbf{Periodic Delay Bias} to model intra-variable delays. It organizes the MTS based on their periodic phase and encourages attention to phase-aligned states. This design can capture periodic delay effects beyond local temporal proximity.
    \item Comprehensive experiments on 10 datasets demonstrate the effectiveness of SpadeTS. SpadeTS achieves the best performance in most evaluation settings and outperforms the strongest baseline by an average of 10.44\% in MSE.
\end{itemize}

\section{Related Works}
Modeling intra- and inter-variable dependencies is central to MTS forecasting. 
Recently, intra-variable dependencies are captured by through autocorrelation \cite{autoformer}, patching \cite{patchtst}, decomposition-based linear mappings \cite{dlinear}, and period-structured modulation \cite{mofo}. Inter-variable dependencies are modeled using variable-wise attention \cite{crossformer,itransformer}, variable clustering \cite{duet}, frequency-domain filtering \cite{filterts}, and graph neural networks \cite{mtgnn,crossgnn,msgnet}. While effective, these methods largely overlook the delay effects within and between variables.

A growing line of studies address delay effects through implicit or explicit modeling. Implicit methods encode delay effects in graph recurrent networks \cite{dgcrn}, memory-augmented models \cite{megacrn}, or synchronous fusion graphs \cite{stsgcn,stfgcn}, but the resulting lag structures remain entangled with hidden representations. 
Explicit methods directly identify lag structures. 
TraverseNet \cite{traversenet} and FC-STGNN \cite{fcstgnn} build global cross-time graphs at the cost of quadratic complexity, while PDFormer \cite{pdformer} incorporates propagation-lag-aware attention into traffic forecasting Transformers. 
VCformer \cite{vcformer} and LIFT \cite{lift} estimate variable-specific lags via cross-correlation analysis and integrate them into attention mechanisms or temporal shifts. 
STDDE \cite{stdde} models delay effects through neural delay differential equations, and MillGNN \cite{millgnn} constructs multi-scale lead-lag graphs for multi-granularity dependency modeling. 
Despite these advances, most existing methods infer lag structures from instantaneous observations, neglecting their inherent stable patterns.

Thus, SpadeTS explicitly incorporates structural patterns into delay modeling. It combines cross-correlation analysis and adaptive graph learning to identify pair-specific lags, while exploiting periodic phases to estimate intra-variable lags beyond simple temporal proximity.

\section{Methodology}
\subsection{Task Formulation}
Let $\boldsymbol{X}_{1:T} = \{\boldsymbol{X}_1, \boldsymbol{X}_2, \ldots, \boldsymbol{X}_T\}$ denote the MTS comprising $N$ variables, where $T$ is the look-back window length. $\boldsymbol{X}_t \in \mathbb{R}^{N}$ represents the observation vector of all variables at time step $t$. Given the historical MTS $\boldsymbol{X}_{1:T} \in \mathbb{R}^{N\times T}$, the goal of MTS forecasting is to learn a mapping function $f_{\theta}(\cdot)$, parameterized by $\theta$, that predicts the future $H$ time steps:
\begin{equation}
    \hat{\boldsymbol{Y}}_{T+1:T+H} = f_{\theta}(\boldsymbol{X}_{1:T}),
\end{equation}
where $\hat{\boldsymbol{Y}}_{T+1:T+H} \in \mathbb{R}^{N \times H}$ is the predicted results.

\subsection{Overview}

\begin{figure}
    \centering
    \includegraphics[width=\linewidth]{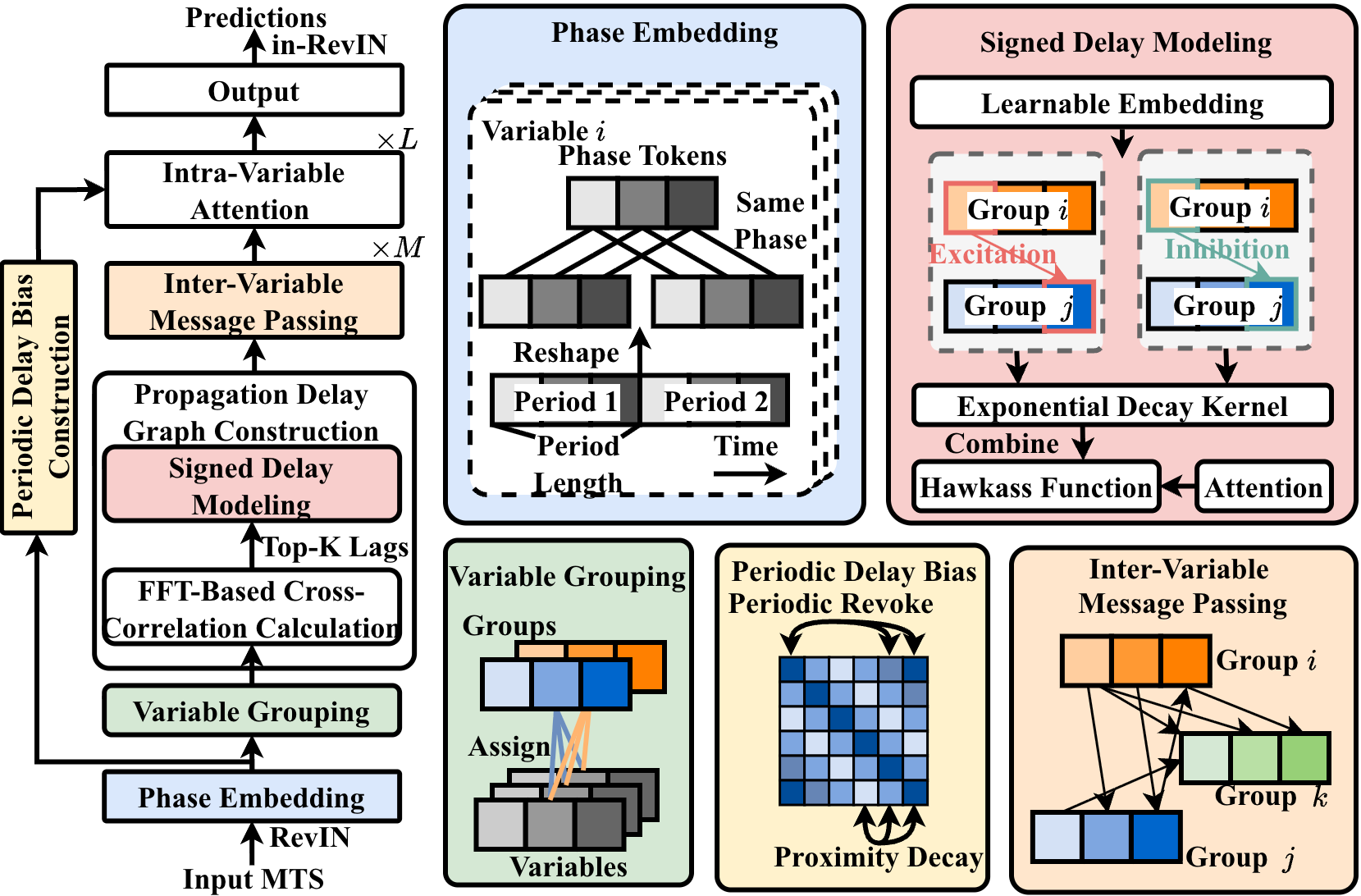}
    \caption{Framework of SpadeTS.}
    \label{fig:framework}
\end{figure}

Fig.~\ref{fig:framework} illustrates the framework of SpadeTS. 
SpadeTS first applies RevIN and performs \textbf{Phase Embedding}, where observations are organized by periodic phases and projected into phase-aligned token representations.
To capture inter-variable dependencies, \textbf{Variable Grouping} clusters variables with similar propagation behaviors and models shared delay patterns at the group level, thereby mitigating fine-grained fluctuations and reducing the lag search space from variable pairs to group pairs. 
\textbf{FFT-Based Cross-Correlation} computes cross-correlations between group representations and selects the top-$K$ nonzero candidate lags for each group pair. \textbf{Signed Delay Kernel Modeling} assigns delay-dependent weights to candidate edges using excitatory and inhibitory terms, producing a propagation delay graph for \textbf{Inter-Variable Message Passing}. The resulting group-level messages are mapped back to the variables. 
To capture intra-variable delay effects, SpadeTS adds learnable phase embeddings to the token representations and applies a stack of self-attention layers to the phase-aligned tokens. In each layer, a learnable \textbf{Periodic Delay Bias}, parameterized by a cyclic lag kernel, is added to the attention logits to model temporal proximity in the periodic space.
After inter-variable propagation modeling and intra-variable periodic encoding, SpadeTS projects the learned representations to the forecasting horizon through a prediction head and applies inverse RevIN to recover the original data scale.

\subsection{Phase Embedding}
We organize the normalized input according to a prescribed period $p$ to form a period-aware representation. Given the normalized input $\hat{\boldsymbol{X}}\in\mathbb{R}^{N\times T}$, we align the observations by their calendar phases and reshape each variable into a periodic grid
$\boldsymbol{X}_{\mathrm{P}}\in\mathbb{R}^{N\times p\times T_p}$,
where $T_p=\lceil T/p\rceil$ denotes the number of positions in each phase sequence. Zero-padding is applied at the beginning when needed so that the most recent observation remains at the end of its phase sequence. Each phase sequence is then projected along the cycle dimension to obtain token representations:
\begin{equation}
    \boldsymbol{H}_{n,i}
    = \operatorname{Linear} (\boldsymbol{X}_{\mathrm{P}}[n,i,:])
    + \boldsymbol{E}_{\mathrm{N}}[n]
    + \boldsymbol{E}_{\mathrm{P}}[\phi_i],
\end{equation}
where $\boldsymbol{H}\in\mathbb{R}^{N\times p\times d}$,
$\boldsymbol{E}_{\mathrm{N}}\in\mathbb{R}^{N\times d}$ is a learnable variable embedding that is added to all phase tokens of the corresponding variable, and
$\boldsymbol{E}_{\mathrm{P}}\in\mathbb{R}^{p\times d}$ is the phase embedding table. 
Both embeddings are optimized during training and kept fixed during inference. 
Let $\tau_{\ast}$ denote the phase of the last observed timestamp within a period. Since the phase tokens are ordered backward from the last observed timestamp, the phase index of the $i$-th token is defined as $\phi_i = (\tau_{\ast}-i) \bmod p$. This index selects the phase embedding associated with each token's calendar position. The resulting token representation $\boldsymbol{H}$ preserves variable identity while aligning tokens with their phases, providing the basis for subsequent delay modeling.

\subsection{Inter-Variable Message Passing with Propagation Delay Graph}
Inter-variable delay effects are often heterogeneous. Different variable pairs may interact through different propagation paths and lags. 
However, directly estimating delays for all variable pairs across all possible lags is computationally expensive and may introduce noisy or spurious dependencies. 
To address this issue, we use a learnable soft assignment to aggregate variables into latent groups, and then identify a small set of dominant lags for each group pair. 
Based on this idea, we introduce a \textbf{Propagation Delay Graph}, which provides a sparse group-level representation of inter-variable delayed dependencies.

\paragraph{Variable Grouping.}
To construct the propagation delay graph, we first aggregate variables into latent groups through a learnable soft assignment matrix
$\boldsymbol{S}\in\mathbb{R}^{N\times G}$, where $S_{n,g}$ denotes the assignment weight of variable $n$ to latent group $g$. Each row of $\boldsymbol{S}$ is normalized so that the assignment weights of a variable over all groups sum to one. Given phase tokens $\boldsymbol{H}\in\mathbb{R}^{N\times p\times d}$, the group-level tokens are computed as
\begin{equation}
    \boldsymbol{H}_{\mathrm{G}} = \boldsymbol{S}^{\top}\boldsymbol{H},
\end{equation}
where $\boldsymbol{H}_{\mathrm{G}} \in \mathbb{R}^{G\times p\times d}$. This grouping reduces the lag search space from variable pairs to group pairs when $G<N$, while retaining differentiable variable-to-group associations.

\paragraph{FFT-Based Cross-Correlation Calculation.}
For each group pair, we use cross-correlation to identify candidate propagation lags. 
Given group-level tokens $\boldsymbol{H}_{{\text{G}}}$, we first pool the hidden dimension and obtain a group-wise phase series
$\bar{\boldsymbol{H}}_{{\text{G}}} \in\mathbb{R}^{G\times p}$, where
$\bar{\boldsymbol{H}}_{{\text{G}}}[u,i]$ denotes the scalar representation of group $u$ at phase $i$. 
For each ordered group pair $(u,v)$, we identify candidate lags by comparing the phase series of the two groups under different circular shifts. To efficiently compute correlations over all possible lags, we perform circular cross-correlation in the frequency domain \cite{autoformer,lift}:
\begin{equation}
    \boldsymbol{r}_{uv}
    =
    \operatorname{IFFT}
    (
    \operatorname{FFT}(\bar{\boldsymbol{H}}_{\mathrm{G}}[v,:])
    \odot
    \overline{\operatorname{FFT}(\bar{\boldsymbol{H}}_{\mathrm{G}}[u,:])}
    ),
\end{equation}
where $\operatorname{FFT}(\cdot)$ and $\operatorname{IFFT}(\cdot)$ denote the fast Fourier transform and its inverse, respectively, $\odot$ denotes element-wise multiplication in the frequency domain, and the overline denotes complex conjugation. $\boldsymbol{r}_{uv}[\tau]$ measures the circular correlation between group $u$ and group $v$ at lag $\tau$.

We discard the zero lag and retain the top-$K$ lags with the largest magnitudes, i.e., $\mathcal{T}_{uv} = \operatorname{TopK}_{\tau\in\{1,\ldots,p-1\}} (|\boldsymbol{r}_{uv}[\tau]|)$. The selected lags $\mathcal{T}_{uv}$ then define a sparse candidate mask over phase tokens between group $u$ and $v$:
\begin{equation}
    \boldsymbol{C}_{uvij}
    =
    \mathbb{I}
    [
    j>i \ \land\ (j-i)\in\mathcal{T}_{uv}
    ],
\end{equation}
where $\boldsymbol{C}\in\{0,1\}^{G\times G\times p\times p}$. 
Here, $i$ and $j$ denote source and target token indices in the phase-aligned token order, respectively, and the constraint $j>i$ retains only positive token-index offsets. 
Thus, $\boldsymbol{C}_{uvij}=1$ indicates that information can propagate from group $u$ at phase $i$ to group $v$ at phase $j$ with high-magnitude circular-correlation lags.

\paragraph{Signed Delay Effect Modeling.}
The sparse mask $\boldsymbol{C}$ only specifies candidate delayed edges, while their strengths should depend on both stable group-phase patterns and input-dependent dynamics. 
We therefore introduce adaptive kernels to reweight the selected edges. Let $\boldsymbol{E}_{\mathrm{pos}},\boldsymbol{E}_{\mathrm{neg}}\in\mathbb{R}^{G\times d_e}$ denote learnable group embeddings, and let $\boldsymbol{E}_{\mathrm{GP}}\in\mathbb{R}^{p\times d_e}$ denote learnable group-level phase embeddings. 
For group $u$ at phase $i$, we first quantify its stable and phase-aware potential to exert a positive or negative influence on other variable groups:
\begin{equation}
    \boldsymbol{M}^{\mathrm{pos}}_{u,i}
    =
    \boldsymbol{E}_{\mathrm{pos}}[u]
    +
    \boldsymbol{E}_{\mathrm{GP}}[i],
    \boldsymbol{M}^{\mathrm{neg}}_{u,i}
    =
    \boldsymbol{E}_{\mathrm{neg}}[u]
    +
    \boldsymbol{E}_{\mathrm{GP}}[i].
\end{equation}
We then compute the pairwise excitatory and inhibitory decay rates as:
\begin{equation}
    \boldsymbol{\beta}^{\mathrm{pos}}_{uvij}
    =
    \sigma(
    (\boldsymbol{M}^{\mathrm{pos}}_{u,i})^{\top}
    \boldsymbol{M}^{\mathrm{pos}}_{v,j}
    ),
    \boldsymbol{\beta}^{\mathrm{neg}}_{uvij}
    =
    \sigma(
    (\boldsymbol{M}^{\mathrm{neg}}_{u,i})^{\top}
    \boldsymbol{M}^{\mathrm{neg}}_{v,j}
    ),
\end{equation}
where $\boldsymbol{\beta}^{\mathrm{pos}}_{uvij},\boldsymbol{\beta}^{\mathrm{neg}}_{uvij}$ are the pairwise positive and negative potentials from group $u$ at phase $i$ to group $v$ at phase $j$. To account for input-dependent delay effects, we introduce a gate from the current group-level tokens:
\begin{equation}
    \boldsymbol{\alpha}_{uvij}
    =
    \sigma (\boldsymbol{Q}_{u,i}^{\top}\boldsymbol{K}_{v,j} /\sqrt{d_a}),
\end{equation}
where 
$\boldsymbol{Q}=\boldsymbol{H}_{\mathrm{G}}\boldsymbol{W}_{Q}$ and 
$\boldsymbol{K}=\boldsymbol{H}_{\mathrm{G}}\boldsymbol{W}_{K}$ are query and key projections of the group-level tokens, with 
$\boldsymbol{W}_{Q},\boldsymbol{W}_{K}\in\mathbb{R}^{d\times d_a}$. 
Thus, $\boldsymbol{\alpha}_{uvij}\in(0,1)$ adaptively controls the delay effect from group $u$ at phase $i$ to group $v$ at phase $j$ according to the current input. Let $\Delta_{ij}=j-i$ denote the propagation lag from phase $i$ to phase $j$. The final delay strength is defined by a Hawkes-inspired kernel \cite{stock,millgnn}, which explicitly considers lags and delay-specific excitatory/inhibitory potentials:
\begin{equation}
\begin{aligned}
    \boldsymbol{\Lambda}_{uvij}
    &=
    \boldsymbol{C}_{uvij}
    \operatorname{ReLU}
    (
    \exp(-\boldsymbol{\beta}^{\mathrm{pos}}_{uvij}\Delta_{ij}) \\
    &\quad -
    (1-\boldsymbol{\alpha}_{uvij})
    \exp(-\boldsymbol{\beta}^{\mathrm{neg}}_{uvij}\Delta_{ij})
    ),
\end{aligned}
\end{equation}
where $\boldsymbol{\Lambda}\in\mathbb{R}^{G\times G\times p\times p}$ denotes the propagation delay graph that characterizes delayed dependencies among group-level phase tokens. The excitatory and inhibitory decay rates determine the two lag-dependent terms, while the input-dependent gate modulates the inhibitory term. The final edge strength is non-negative due to the ReLU operation and can therefore be used directly as a message-passing weight.

\paragraph{Propagation Delay Message Passing.}
Given the propagation delay graph, we perform message passing along the inferred propagation paths to exchange information among group-level phase tokens. Let $\widetilde{\boldsymbol{H}}_{\mathrm{G}}^{(0)}\in\mathbb{R}^{Gp\times d}$ denote the flattened initial group-level tokens, and let $\boldsymbol{A}\in\mathbb{R}^{Gp\times Gp}$ denote the flattened form of $\boldsymbol{\Lambda}$, where each node corresponds to a group-phase token and each edge represents a weighted delayed dependency between two group-phase tokens.

The group-level representations are updated through $M$ message-passing layers. At the $l$-th layer, the neighboring group-phase tokens are aggregated using the row-normalized adjacency matrix $\bar{\boldsymbol{A}}$:
\begin{equation}
    \boldsymbol{M}_{\mathrm{G}}^{(l)}
    =
    \operatorname{Dropout}
    (
    \operatorname{ReLU}
    (
    \operatorname{MLP}^{(l)}
    (
    \bar{\boldsymbol{A}}\,
    \widetilde{\boldsymbol{H}}_{\mathrm{G}}^{(l)}
    \boldsymbol{\Theta}^{(l)}
    )
   )
    ),
\end{equation}
where $\widetilde{\boldsymbol{H}}_{\mathrm{G}}^{(l)}\in\mathbb{R}^{Gp\times d}$ is the flattened group-level representation, $\boldsymbol{\Theta}^{(l)}\in\mathbb{R}^{d\times d}$ is a learnable transformation matrix, and the MLP consists of a linear layer, GELU, and dropout. The layer output is obtained using a residual connection:
$\widetilde{\boldsymbol{H}}_{\mathrm{G}}^{(l+1)}=\widetilde{\boldsymbol{H}}_{\mathrm{G}}^{(l)}+\boldsymbol{M}_{\mathrm{G}}^{(l)}$.
When enabled, RMSNorm is applied before aggregation and after the residual update. After $M$ layers, the output is reshaped into
$\boldsymbol{Z}_{\mathrm{G}}\in\mathbb{R}^{G\times p\times d}$. We then redistribute the group-level messages to variable-level tokens through the learned assignment matrix:
$
\boldsymbol{Z}^{\mathrm{inter}}
=
\operatorname{MLP}
(
\boldsymbol{S}
\boldsymbol{Z}_{\mathrm{G}}
),
$
where $\boldsymbol{Z}^{\mathrm{inter}}\in\mathbb{R}^{N\times p\times d}$ denotes the inter-variable message representation. 
Finally, the variable-level representation is updated through a residual connection:
$
    \boldsymbol{H}^{\mathrm{inter}}
    =
    \boldsymbol{H}
    +
    \boldsymbol{Z}^{\mathrm{inter}}.
$

\subsection{Intra-Variable Attention with Periodic Delay Bias}
To model intra-variable delay effects, we equip self-attention with a \textbf{Periodic Delay Bias}. 
Unlike standard temporal attention that mainly relies on content-based token similarity, the proposed bias provides an explicit inductive prior over the periodic phase space. 
Since the input tokens have already been aligned with their corresponding phase embeddings, the attention module can distinguish absolute phase identities. 
On this basis, the periodic delay bias further introduces a cyclic lag kernel to encode relative phase distances within a period of length $p$. 
By adding this bias to the attention logits, each variable is encouraged to attend not only to content-similar tokens, but also to phase tokens that are temporally close or recurrently aligned in the periodic space.

\paragraph{Periodic Delay Bias Construction.}
In addition to the absolute phase information encoded in the token embeddings, we construct a cyclic lag bias over the phase circle. Let $\boldsymbol{\delta}\in\mathbb{R}^{p\times p}$ denote the circular distance matrix, where $\delta_{ij}=\min(|i-j|,\;p-|i-j|),i,j\in\{0,\ldots,p-1\}$. Following the periodic kernel in MoFo \cite{mofo}, we define:
\begin{equation}
\boldsymbol{B}
=
\log(
\frac{1}{1+\exp(a(\boldsymbol{\delta}-b))}
+
\kappa \frac{\exp(-\boldsymbol{\delta})}{1+\exp(ab)}
),
\end{equation}
where all operations on $\boldsymbol{\delta}$ are element-wise. $a=\sigma(\boldsymbol{a}_1\boldsymbol{a}_2)$ that controls the sharpness of the kernel, and $b=\sigma(\boldsymbol{b}_1\boldsymbol{b}_2)\cdot p$ that denotes the learned lag center. 
Here, $\boldsymbol{a}_1,\boldsymbol{b}_1\in\mathbb{R}^{1\times p}$ and 
$\boldsymbol{a}_2,\boldsymbol{b}_2\in\mathbb{R}^{p\times 1}$ are learnable parameters. 
$\sigma(\cdot)$ is the sigmoid function. The first term is a distance-dependent component whose transition is controlled by $b$, while the second term adds a distance-decaying local component. $\kappa$ is a learnable scalar that controls their balance. The logarithm of this cyclic kernel is added to the content-based attention logits, encouraging attention to reflect both learned periodic distance structure and local phase proximity.

\paragraph{Periodic Delay Bias in Attention.}
After inter-variable propagation, SpadeTS applies intra-variable attention to model periodic-aware delayed dependencies within each variable independently, defined as:
\begin{equation}
\label{eq:intra-block}
\begin{aligned}
    \boldsymbol{U}
    &=
    \boldsymbol{H}^{\mathrm{inter}}
    +
    \operatorname{IntraAtten}
    \left(
    \operatorname{RMSNorm}(\boldsymbol{H}^{\mathrm{inter}})
    \right), \\
    \boldsymbol{H}^{\mathrm{intra}}
    &=
    \boldsymbol{U}
    +
    \operatorname{FFN}
    \left(
    \operatorname{RMSNorm}(\boldsymbol{U})
    \right).
    \end{aligned}
\end{equation}
Given a certain hidden representation $\boldsymbol{Z}$, $\operatorname{IntraAtten}$ is formulated as:
$
\operatorname{IntraAtten}(\boldsymbol{Z})
=\operatorname{softmax}
(\boldsymbol{Q}\boldsymbol{K}^{\top}/\sqrt{d_h}+\boldsymbol{B})
\boldsymbol{V},
$
where the query, key, and value are computed from the pre-normalized input $\boldsymbol{Z}$, i.e., $ \boldsymbol{Q}=\boldsymbol{Z}\boldsymbol{W}^{Q},
\boldsymbol{K}=\boldsymbol{Z}\boldsymbol{W}^{K},
\boldsymbol{V}=\boldsymbol{Z}\boldsymbol{W}^{V}$. The pre-normalization is applied once outside the attention block, as shown in Eq.~\eqref{eq:intra-block}. The periodic delay bias $\boldsymbol{B}\in\mathbb{R}^{p\times p}$ is added to the attention logits. 
The bias is shared across variables and broadcast to all attention heads, preserving content-based query-key matching while favoring phase pairs with learned periodic delay patterns.
FFN is implemented with a SwiGLU block:
$\operatorname{FFN}(\boldsymbol{U})
=
(
\operatorname{SiLU}(\boldsymbol{U}\boldsymbol{W}^{1})
\odot
\boldsymbol{U}\boldsymbol{W}^{2}
)
\boldsymbol{W}^{3}$. $\odot$ denotes element-wise multiplication.
The final intra-variable representation is $\boldsymbol{H}^{\mathrm{intra}}=\boldsymbol{H}_L$ after $L$ layer intra-variable attentions.

\subsection{Output}
By integrating inter-variable propagation with intra-variable periodic encoding, SpadeTS produces a final token representation that captures delay effects at both levels: $\boldsymbol{H}^{\mathrm{intra}}\in\mathbb{R}^{N\times p\times d}$. 
The prediction head flattens $\boldsymbol{H}^{\mathrm{intra}}$ along the phase token dimension and projects it to the forecasting horizon:
$\hat{\boldsymbol{Y}} = \operatorname{RevIN}^{-1}(\operatorname{Linear}(\operatorname{Flatten}(\boldsymbol{H}^{\mathrm{intra}})))$, where $\hat{\boldsymbol{Y}}\in\mathbb{R}^{N\times H}$ is the predicted result. 
The linear head is shared across variables and maps the flattened phase tokens of each variable to its $H$-step future.

Following the existing frequency-based loss \cite{tfb,xia2026timeemb}, the model is optimized with a mean-squared error and a complex spectral loss:
\begin{equation}
\mathcal{L} = \mathcal{L}_{\mathrm{spec}} + \lambda_{\mathrm{MSE}}\mathcal{L}_{\mathrm{MSE}},
\end{equation}
where $\lambda_{\mathrm{MSE}}$ is the auxiliary-loss weight. For a target series $\boldsymbol Y$ and its prediction $\hat{\boldsymbol Y}$, define the real-FFT coefficients $\boldsymbol F=\operatorname{rFFT}(\boldsymbol Y), \hat{\boldsymbol F}=\operatorname{rFFT}(\hat{\boldsymbol Y})$, where $\boldsymbol F,\hat{\boldsymbol F}\in\mathbb C^{K\times N}$ and $K=\left\lfloor\frac H2\right\rfloor+1$. For each variable $n$, define $
q_n=\frac{1}{K}\sum_{k=0}^{K-1}|\hat F_{k,n}-F_{k,n}|$, where \(|\cdot|\) denotes the modulus of a complex value. The spectral loss is:
\begin{equation}
\mathcal{L}_{\mathrm{spec}}
=
\sum_{n=1}^{N}
\frac{q_n}{\operatorname{sg}(s_n)}
\max_{n'}\operatorname{sg}(s_{n'}),
\end{equation}
where $s_n=\max(q_n,\epsilon), \epsilon=10^{-8}$, and $\operatorname{sg}(\cdot)$ is the stop-gradient operator.


\section{Experiments}
\subsection{Experimental Setup}
\textbf{Datasets.} We evaluate SpadeTS on 10 MTS datasets, with sampling frequencies from 5 minutes to 1 week and variable counts from 5 to 321. The statistics of each dataset are summarized in Table~\ref{tab:datasets}. Following existing works \cite{itransformer,tfb}, the ETT subsets adopt a 6:2:2 chronological split, whereas the remaining datasets use the 7:1:2 split. The pre-defined period length $p$ is followed by TFB \cite{tfb}. \textbf{Baselines.} We compare SpadeTS with 14 representative baselines, including SEER~\cite{seer}, XLinear~\cite{xlinear}, TimeMosaic~\cite{timemosaic}, SRSNet~\cite{srsnet}, TFPS~\cite{tfps}, MoFo~\cite{mofo}, Amplifier~\cite{amplifier},  FilterTS~\cite{filterts}, MSGNet~\cite{msgnet}, iTransformer~\cite{itransformer}, LIFT~\cite{lift}, VCFormer~\cite{vcformer}, MillGNN~\cite{millgnn}, and PatchTST~\cite{patchtst}. 
Among them, LIFT, VCFormer, and MillGNN are explicit delay modeling methods. 
\textbf{Implementation Details.}
All experiments are conducted on 16 Alibaba T-Head Zhenwu 810E PPUs, each equipped with 96 GB of memory. SpadeTS is trained with Adam, using early stopping with patience $\in[10,30]$. We evaluate MSE and MAE under the TFB protocol \cite{tfb}. The forecasting horizons are $H\in\{96,192,336,720\}$ for ETT, Electricity, Weather, and Exchange; $H\in\{24,36,48,60\}$ for ILI and NASDAQ; and $H\in\{12,24,48,96\}$ for PEMS08. The look-back length is $T=96$ for most datasets, while Weather and ILI use $T=288$ and $T=104$, respectively, as their periods exceed 96. Results are averaged over the four random seeds, with the checkpoint selected by validation MSE.
\begin{table}[t]
\caption{Statistics of multivariate datasets.}
\label{tab:datasets}
\centering
\resizebox{\columnwidth}{!}{
\begin{tabular}{cccccccc}
\toprule
Dataset & Domain & Frequency & Period Len. & Series Len. & Dim & Split\\
\midrule
ETTh1 & Electricity & 1 hour & 24 &17,420 & 7 & 6:2:2 \\
ETTh2 & Electricity & 1 hour & 24 & 17,420 & 7 & 6:2:2 \\
ETTm1 & Electricity & 15 mins & 96 & 69,680 & 7 & 6:2:2 \\
ETTm2 & Electricity & 15 mins & 96 & 69,680 & 7 & 6:2:2 \\
Weather & Environment & 10 mins & 144 & 52,696 & 21 & 7:1:2 \\
Electricity & Electricity & 1 hour & 24 & 26,304 & 321 & 7:1:2 \\
Exchange & Economics & 1 day & 7 & 7,588 & 8 & 7:1:2 \\
ILI & Health & 1 week & 52 & 966 & 7 & 7:1:2 \\
NASDAQ & Finance & 1 day & 7 & 1,245 & 5 & 7:1:2 \\
PEMS08 & Transportation & 5 mins & 12 & 17,856 & 170 & 7:1:2 \\
\bottomrule
\end{tabular}}
\end{table}

\begin{table*}[t]
\centering
\caption{Comparison of SpadeTS and the baselines. 
We set the look-back length to $T=96$ for most datasets.}
\label{tab:main_results}
\resizebox{2\columnwidth}{!}{
\begin{tabular}{c|c|cc|cc|cc|cc|cc|cc|cc|cc|cc|cc|cc|cc}
\toprule
\multicolumn{2}{c|}{\multirow{2}{*}{Models}} & \multicolumn{2}{c|}{SpadeTS} & \multicolumn{2}{c|}{SEER} & \multicolumn{2}{c|}{XLinear} & \multicolumn{2}{c|}{TimeMosaic} & \multicolumn{2}{c|}{MoFo$*$} & \multicolumn{2}{c|}{SRSNet} & \multicolumn{2}{c|}{Amplifier} & \multicolumn{2}{c|}{TFPS} & \multicolumn{2}{c|}{FilterTS} & \multicolumn{2}{c|}{MSGNet} & \multicolumn{2}{c|}{iTransformer} & \multicolumn{2}{c}{PatchTST} \\
\multicolumn{2}{c|}{} & \multicolumn{2}{c|}{(Ours)} & \multicolumn{2}{c|}{(2026)} & \multicolumn{2}{c|}{(2026)} & \multicolumn{2}{c|}{(2026)} & \multicolumn{2}{c|}{(2025)} & \multicolumn{2}{c|}{(2025)} & \multicolumn{2}{c|}{(2025)} & \multicolumn{2}{c|}{(2025)} & \multicolumn{2}{c|}{(2025)} & \multicolumn{2}{c|}{(2024)} & \multicolumn{2}{c|}{(2024)} & \multicolumn{2}{c}{(2023)} \\
\addlinespace\cline{1-26} \addlinespace
\multicolumn{2}{c|}{Metrics} & MSE & MAE & MSE & MAE& MSE & MAE & MSE & MAE & MSE & MAE & MSE & MAE & MSE & MAE & MSE & MAE & MSE & MAE & MSE & MAE & MSE & MAE & MSE & MAE \\
\midrule
\multirow[c]{5}{*}{\rotatebox{90}{ETTh1}}
 & 96 & \textcolor{red}{\textbf{0.362}} & \textcolor{blue}{\underline{0.389}} & 0.366 & \textcolor{red}{\textbf{0.385}} & 0.368 & 0.392 & 0.369 & 0.389 & \textcolor{blue}{\underline{0.363}} & 0.393 & 0.383 & 0.395 & 0.378 & 0.390 & 0.397 & 0.412 & 0.436 & 0.415 & 0.390 & 0.411 & 0.378 & 0.395 & 0.386 & 0.405 \\
 & 192 & \textcolor{red}{\textbf{0.408}} & 0.418 & 0.417 & \textcolor{blue}{\underline{0.416}} & 0.418 & 0.420 & 0.416 & \textcolor{red}{\textbf{0.415}} & \textcolor{blue}{\underline{0.408}} & 0.420 & 0.433 & 0.422 & 0.433 & 0.420 & 0.446 & 0.441 & 0.542 & 0.491 & 0.442 & 0.442 & 0.435 & 0.424 & 0.441 & 0.436 \\
 & 336 & \textcolor{red}{\textbf{0.433}} & \textcolor{red}{\textbf{0.433}} & 0.454 & 0.435 & 0.457 & 0.438 & 0.454 & 0.435 & \textcolor{blue}{\underline{0.436}} & \textcolor{blue}{\underline{0.434}} & 0.476 & 0.446 & 0.484 & 0.445 & 0.489 & 0.467 & 0.539 & 0.486 & 0.480 & 0.468 & 0.485 & 0.447 & 0.487 & 0.458 \\
 & 720 & \textcolor{blue}{\underline{0.441}} & \textcolor{blue}{\underline{0.452}} & 0.456 & 0.459 & 0.459 & 0.462 & 0.461 & 0.458 & \textcolor{red}{\textbf{0.430}} & \textcolor{red}{\textbf{0.449}} & 0.474 & 0.471 & 0.480 & 0.462 & 0.513 & 0.510 & 0.566 & 0.522 & 0.494 & 0.488 & 0.496 & 0.472 & 0.503 & 0.491 \\
 & Avg & \textcolor{blue}{\underline{0.411}} & \textcolor{red}{\textbf{0.423}} & 0.423 & 0.424 & 0.426 & 0.428 & 0.425 & 0.424 & \textcolor{red}{\textbf{0.409}} & \textcolor{blue}{\underline{0.424}} & 0.442 & 0.433 & 0.444 & 0.429 & 0.461 & 0.458 & 0.521 & 0.478 & 0.452 & 0.452 & 0.449 & 0.434 & 0.454 & 0.448 \\
 
\midrule
\multirow[c]{5}{*}{\rotatebox{90}{ETTh2}}
 & 96 & \textcolor{blue}{\underline{0.277}} & 0.330 & 0.281 & \textcolor{blue}{\underline{0.329}} & 0.285 & 0.330 & 0.286 & 0.332 & \textcolor{red}{\textbf{0.274}} & \textcolor{red}{\textbf{0.325}} & 0.296 & 0.345 & 0.287 & 0.332 & 0.340 & 0.394 & 0.345 & 0.378 & 0.328 & 0.371 & 0.291 & 0.342 & 0.297 & 0.349 \\
 & 192 & \textcolor{red}{\textbf{0.348}} & \textcolor{red}{\textbf{0.378}} & 0.358 & 0.379 & 0.359 & 0.380 & 0.362 & 0.380 & \textcolor{blue}{\underline{0.354}} & \textcolor{blue}{\underline{0.379}} & 0.369 & 0.392 & 0.360 & 0.382 & 0.482 & 0.479 & 0.419 & 0.422 & 0.402 & 0.414 & 0.372 & 0.390 & 0.380 & 0.400 \\
 & 336 & \textcolor{red}{\textbf{0.391}} & \textcolor{red}{\textbf{0.412}} & \textcolor{blue}{\underline{0.401}} & \textcolor{blue}{\underline{0.413}} & 0.405 & 0.418 & 0.409 & 0.416 & 0.417 & 0.423 & 0.413 & 0.425 & 0.417 & 0.421 & 0.591 & 0.541 & 0.473 & 0.465 & 0.435 & 0.443 & 0.419 & 0.431 & 0.428 & 0.432 \\
 & 720 & 0.406 & 0.431 & \textcolor{red}{\textbf{0.384}} & \textcolor{red}{\textbf{0.417}} & \textcolor{blue}{\underline{0.391}} & \textcolor{blue}{\underline{0.420}} & 0.396 & 0.422 & 0.428 & 0.448 & 0.425 & 0.444 & 0.412 & 0.433 & 0.839 & 0.661 & 0.472 & 0.467 & 0.417 & 0.441 & 0.431 & 0.450 & 0.427 & 0.445 \\
 & Avg & \textcolor{red}{\textbf{0.355}} & 0.388 & \textcolor{blue}{\underline{0.356}} & \textcolor{red}{\textbf{0.385}} & 0.360 & \textcolor{blue}{\underline{0.387}} & 0.363 & 0.387 & 0.368 & 0.394 & 0.376 & 0.401 & 0.369 & 0.392 & 0.563 & 0.519 & 0.427 & 0.433 & 0.396 & 0.417 & 0.378 & 0.403 & 0.383 & 0.407 \\
 
\midrule
\multirow[c]{5}{*}{\rotatebox{90}{ETTm1}}
 & 96 & \textcolor{red}{\textbf{0.302}} & 0.342 & \textcolor{blue}{\underline{0.308}} & \textcolor{red}{\textbf{0.337}} & 0.312 & 0.340 & 0.308 & \textcolor{blue}{\underline{0.338}} & 0.316 & 0.352 & 0.319 & 0.358 & 0.316 & 0.343 & 0.346 & 0.374 & 0.368 & 0.385 & 0.319 & 0.366 & 0.326 & 0.361 & 0.334 & 0.368 \\
 & 192 & \textcolor{red}{\textbf{0.347}} & 0.374 & 0.361 & \textcolor{blue}{\underline{0.369}} & 0.365 & 0.372 & 0.364 & \textcolor{red}{\textbf{0.368}} & \textcolor{blue}{\underline{0.354}} & 0.376 & 0.359 & 0.381 & 0.369 & 0.369 & 0.382 & 0.391 & 0.421 & 0.406 & 0.376 & 0.397 & 0.363 & 0.384 & 0.377 & 0.391 \\
 & 336 & \textcolor{red}{\textbf{0.372}} & 0.395 & 0.391 & \textcolor{blue}{\underline{0.391}} & 0.391 & 0.394 & 0.394 & \textcolor{red}{\textbf{0.390}} & \textcolor{blue}{\underline{0.383}} & 0.399 & 0.391 & 0.404 & 0.401 & 0.392 & 0.410 & 0.415 & 0.440 & 0.419 & 0.417 & 0.422 & 0.395 & 0.406 & 0.426 & 0.420 \\
 & 720 & \textcolor{red}{\textbf{0.424}} & \textcolor{blue}{\underline{0.428}} & 0.450 & 0.429 & 0.452 & 0.429 & 0.460 & \textcolor{red}{\textbf{0.428}} & \textcolor{blue}{\underline{0.436}} & 0.433 & 0.470 & 0.436 & 0.461 & 0.429 & 0.473 & 0.451 & 0.557 & 0.473 & 0.481 & 0.458 & 0.456 & 0.441 & 0.491 & 0.459 \\
 & Avg & \textcolor{red}{\textbf{0.362}} & 0.385 & 0.378 & \textcolor{blue}{\underline{0.382}} & 0.380 & 0.384 & 0.381 & \textcolor{red}{\textbf{0.381}} & \textcolor{blue}{\underline{0.372}} & 0.390 & 0.385 & 0.395 & 0.387 & 0.383 & 0.403 & 0.408 & 0.447 & 0.421 & 0.398 & 0.411 & 0.385 & 0.398 & 0.407 & 0.410 \\
 
\midrule
\multirow[c]{5}{*}{\rotatebox{90}{ETTm2}}
 & 96 & \textcolor{red}{\textbf{0.165}} & \textcolor{red}{\textbf{0.244}} & 0.172 & 0.249 & 0.173 & 0.251 & \textcolor{blue}{\underline{0.170}} & \textcolor{blue}{\underline{0.248}} & 0.171 & 0.251 & 0.181 & 0.267 & 0.174 & 0.252 & 0.193 & 0.293 & 0.200 & 0.277 & 0.177 & 0.262 & 0.177 & 0.258 & 0.180 & 0.264 \\
 & 192 & \textcolor{red}{\textbf{0.229}} & \textcolor{red}{\textbf{0.288}} & 0.238 & 0.294 & 0.239 & 0.295 & 0.236 & \textcolor{blue}{\underline{0.291}} & \textcolor{blue}{\underline{0.236}} & 0.295 & 0.243 & 0.306 & 0.240 & 0.297 & 0.284 & 0.361 & 0.261 & 0.315 & 0.247 & 0.307 & 0.243 & 0.301 & 0.250 & 0.309 \\
 & 336 & \textcolor{red}{\textbf{0.288}} & \textcolor{red}{\textbf{0.330}} & 0.297 & 0.334 & 0.299 & 0.336 & \textcolor{blue}{\underline{0.295}} & \textcolor{blue}{\underline{0.331}} & 0.295 & 0.335 & 0.306 & 0.346 & 0.302 & 0.335 & 0.382 & 0.429 & 0.320 & 0.353 & 0.312 & 0.346 & 0.302 & 0.340 & 0.311 & 0.348 \\
 & 720 & \textcolor{red}{\textbf{0.388}} & \textcolor{blue}{\underline{0.388}} & 0.395 & 0.390 & 0.397 & 0.392 & \textcolor{blue}{\underline{0.392}} & \textcolor{red}{\textbf{0.386}} & 0.399 & 0.393 & 0.407 & 0.399 & 0.403 & 0.393 & 0.558 & 0.525 & 0.420 & 0.408 & 0.414 & 0.403 & 0.404 & 0.398 & 0.412 & 0.407 \\
 & Avg & \textcolor{red}{\textbf{0.268}} & \textcolor{red}{\textbf{0.313}} & 0.275 & 0.317 & 0.277 & 0.319 & \textcolor{blue}{\underline{0.273}} & \textcolor{blue}{\underline{0.314}} & 0.275 & 0.318 & 0.284 & 0.330 & 0.280 & 0.319 & 0.354 & 0.402 & 0.300 & 0.338 & 0.287 & 0.330 & 0.281 & 0.324 & 0.288 & 0.332 \\
 
\midrule
\multirow[c]{5}{*}{\rotatebox{90}{Weather$*$}}
 & 96 & \textcolor{red}{\textbf{0.145}} & \textcolor{blue}{\underline{0.190}} & 0.162 & 0.198 & 0.152 & 0.191 & 0.165 & 0.198 & 0.161 & 0.203 & 0.157 & 0.205 & \textcolor{blue}{\underline{0.150}} & \textcolor{red}{\textbf{0.186}} & 0.180 & 0.243 & 0.162 & 0.207 & 0.163 & 0.212 & 0.163 & 0.207 & 0.158 & 0.205 \\
 & 192 & \textcolor{red}{\textbf{0.189}} & \textcolor{blue}{\underline{0.233}} & \textcolor{blue}{\underline{0.193}} & \textcolor{red}{\textbf{0.229}} & 0.195 & 0.235 & 0.215 & 0.243 & 0.207 & 0.246 & 0.211 & 0.240 & 0.194 & 0.234 & 0.219 & 0.278 & 0.209 & 0.252 & 0.212 & 0.254 & 0.224 & 0.258 & 0.202 & 0.248 \\
 & 336 & \textcolor{red}{\textbf{0.239}} & \textcolor{blue}{\underline{0.273}} & 0.268 & 0.284 & 0.248 & 0.275 & 0.272 & 0.286 & 0.262 & 0.287 & 0.248 & 0.283 & \textcolor{blue}{\underline{0.246}} & \textcolor{red}{\textbf{0.271}} & 0.264 & 0.316 & 0.263 & 0.292 & 0.272 & 0.299 & 0.278 & 0.298 & 0.256 & 0.310 \\
 & 720 & \textcolor{red}{\textbf{0.318}} & \textcolor{blue}{\underline{0.327}} & 0.344 & 0.336 & 0.325 & 0.328 & 0.353 & 0.340 & 0.340 & 0.339 & \textcolor{blue}{\underline{0.323}} & 0.336 & 0.328 & \textcolor{red}{\textbf{0.326}} & 0.326 & 0.365 & 0.344 & 0.344 & 0.350 & 0.348 & 0.357 & 0.350 & 0.329 & 0.338 \\
 & Avg & \textcolor{red}{\textbf{0.223}} & \textcolor{blue}{\underline{0.256}} & 0.242 & 0.262 & 0.230 & 0.257 & 0.251 & 0.267 & 0.243 & 0.269 & 0.235 & 0.266 & \textcolor{blue}{\underline{0.229}} & \textcolor{red}{\textbf{0.254}} & 0.247 & 0.300 & 0.244 & 0.274 & 0.249 & 0.278 & 0.256 & 0.278 & 0.236 & 0.275 \\
 
\midrule
\multirow[c]{5}{*}{\rotatebox{90}{Electricity}}
 & 96 & \textcolor{red}{\textbf{0.138}} & \textcolor{blue}{\underline{0.228}} & 0.142 & \textcolor{red}{\textbf{0.225}} & \textcolor{blue}{\underline{0.141}} & 0.230 & 0.160 & 0.258 & 0.163 & 0.251 & 0.161 & 0.252 & 0.160 & 0.244 & 0.210 & 0.302 & 0.222 & 0.304 & 0.165 & 0.274 & 0.148 & 0.242 & 0.148 & 0.240 \\
 & 192 & \textcolor{red}{\textbf{0.152}} & \textcolor{blue}{\underline{0.242}} & \textcolor{blue}{\underline{0.158}} & \textcolor{red}{\textbf{0.240}} & 0.159 & 0.245 & 0.174 & 0.269 & 0.171 & 0.260 & 0.172 & 0.261 & 0.169 & 0.253 & 0.210 & 0.305 & 0.215 & 0.307 & 0.184 & 0.292 & 0.165 & 0.257 & 0.162 & 0.253 \\
 & 336 & \textcolor{red}{\textbf{0.168}} & \textcolor{blue}{\underline{0.260}} & \textcolor{blue}{\underline{0.174}} & \textcolor{red}{\textbf{0.257}} & 0.176 & 0.262 & 0.189 & 0.283 & 0.187 & 0.275 & 0.190 & 0.279 & 0.185 & 0.268 & 0.223 & 0.319 & 0.237 & 0.325 & 0.195 & 0.302 & 0.180 & 0.274 & 0.178 & 0.269 \\
 & 720 & \textcolor{red}{\textbf{0.198}} & \textcolor{blue}{\underline{0.286}} & \textcolor{blue}{\underline{0.201}} & \textcolor{red}{\textbf{0.282}} & 0.203 & 0.292 & 0.225 & 0.304 & 0.227 & 0.309 & 0.231 & 0.313 & 0.221 & 0.300 & 0.258 & 0.350 & 0.279 & 0.361 & 0.231 & 0.332 & 0.218 & 0.305 & 0.225 & 0.317 \\
 & Avg & \textcolor{red}{\textbf{0.164}} & \textcolor{blue}{\underline{0.254}} & \textcolor{blue}{\underline{0.169}} & \textcolor{red}{\textbf{0.251}} & 0.170 & 0.257 & 0.187 & 0.279 & 0.187 & 0.274 & 0.188 & 0.276 & 0.184 & 0.266 & 0.225 & 0.319 & 0.238 & 0.324 & 0.194 & 0.300 & 0.178 & 0.270 & 0.178 & 0.270 \\

\midrule
\multirow[c]{5}{*}{\rotatebox{90}{Exchange}}
 & 96 & \textcolor{red}{\textbf{0.079}} & \textcolor{red}{\textbf{0.196}} & 0.087 & 0.206 & 0.085 & 0.202 & 0.082 & 0.200 & 0.085 & 0.202 & 0.084 & 0.202 & 0.089 & 0.207 & 0.083 & 0.262 & \textcolor{blue}{\underline{0.081}} & \textcolor{blue}{\underline{0.199}} & 0.102 & 0.230 & 0.086 & 0.205 & 0.087 & 0.205 \\
 & 192 & \textcolor{red}{\textbf{0.157}} & \textcolor{red}{\textbf{0.283}} & 0.187 & 0.310 & 0.175 & 0.296 & \textcolor{blue}{\underline{0.169}} & \textcolor{blue}{\underline{0.294}} & 0.186 & 0.307 & 0.176 & 0.298 & 0.184 & 0.304 & 0.174 & 0.297 & 0.171 & 0.294 & 0.195 & 0.317 & 0.177 & 0.299 & 0.177 & 0.300 \\
 & 336 & \textcolor{red}{\textbf{0.248}} & \textcolor{red}{\textbf{0.367}} & 0.377 & 0.444 & 0.335 & 0.418 & 0.328 & 0.414 & 0.346 & 0.429 & 0.329 & 0.415 & 0.349 & 0.426 & \textcolor{blue}{\underline{0.310}} & \textcolor{blue}{\underline{0.398}} & 0.321 & 0.409 & 0.359 & 0.436 & 0.331 & 0.417 & 0.321 & 0.410 \\
 & 720 & \textcolor{red}{\textbf{0.749}} & \textcolor{blue}{\underline{0.684}} & 0.939 & 0.736 & 0.832 & 0.690 & \textcolor{blue}{\underline{0.812}} & \textcolor{red}{\textbf{0.680}} & 0.976 & 0.751 & 0.845 & 0.692 & 0.940 & 0.731 & 1.011 & 0.756 & 0.837 & 0.688 & 0.940 & 0.738 & 0.846 & 0.693 & 0.844 & 0.693 \\
 & Avg & \textcolor{red}{\textbf{0.308}} & \textcolor{red}{\textbf{0.382}} & 0.397 & 0.424 & 0.357 & 0.401 & \textcolor{blue}{\underline{0.348}} & \textcolor{blue}{\underline{0.397}} & 0.398 & 0.422 & 0.358 & 0.402 & 0.390 & 0.417 & 0.394 & 0.428 & 0.352 & 0.397 & 0.399 & 0.430 & 0.360 & 0.403 & 0.357 & 0.402 \\
 
\midrule
\multirow[c]{5}{*}{\rotatebox{90}{ILI$*$}}
 & 24 & \textcolor{red}{\textbf{1.547}} & \textcolor{red}{\textbf{0.765}} & 1.797 & 0.822 & \textcolor{blue}{\underline{1.710}} & 0.830 & 2.014 & 0.913 & 1.784 & \textcolor{blue}{\underline{0.810}} & 2.924 & 1.236 & 2.034 & 0.924 & 2.009 & 0.917 & 2.318 & 1.015 & 2.241 & 0.951 & 1.800 & 0.851 & 1.935 & 0.872 \\
 & 36 & \textcolor{red}{\textbf{1.593}} & \textcolor{red}{\textbf{0.763}} & 1.799 & 0.841 & 1.722 & 0.835 & 1.928 & 0.904 & \textcolor{blue}{\underline{1.704}} & \textcolor{blue}{\underline{0.827}} & 3.044 & 1.259 & 1.927 & 0.932 & 2.082 & 0.941 & 2.430 & 1.045 & 2.344 & 0.939 & 1.763 & 0.871 & 1.870 & 0.867 \\
 & 48 & \textcolor{red}{\textbf{1.592}} & \textcolor{red}{\textbf{0.797}} & 1.717 & 0.844 & 1.695 & 0.824 & 2.089 & 0.963 & \textcolor{blue}{\underline{1.682}} & \textcolor{blue}{\underline{0.807}} & 3.137 & 1.273 & 1.920 & 0.937 & 2.109 & 0.951 & 2.510 & 1.055 & 2.461 & 1.007 & 1.705 & 0.898 & 1.984 & 0.921 \\
 & 60 & \textcolor{red}{\textbf{1.503}} & \textcolor{red}{\textbf{0.791}} & 1.921 & 0.884 & 1.688 & \textcolor{blue}{\underline{0.831}} & 2.153 & 0.983 & \textcolor{blue}{\underline{1.667}} & 0.840 & 3.300 & 1.305 & 1.891 & 0.936 & 2.145 & 0.971 & 2.417 & 1.041 & 2.238 & 0.933 & 1.973 & 0.981 & 1.904 & 0.893 \\
 & Avg & \textcolor{red}{\textbf{1.559}} & \textcolor{red}{\textbf{0.779}} & 1.809 & 0.848 & \textcolor{blue}{\underline{1.704}} & 0.830 & 2.046 & 0.941 & 1.709 & \textcolor{blue}{\underline{0.821}} & 3.101 & 1.268 & 1.943 & 0.932 & 2.086 & 0.945 & 2.419 & 1.039 & 2.321 & 0.958 & 1.810 & 0.900 & 1.923 & 0.888 \\
 
\midrule
\multirow[c]{5}{*}{\rotatebox{90}{NASDAQ$*$}}
 & 24 & \textcolor{red}{\textbf{0.435}} & \textcolor{blue}{\underline{0.480}} & 0.681 & 0.608 & 0.582 & 0.552 & 0.646 & 0.580 & \textcolor{blue}{\underline{0.500}} & 0.486 & 1.091 & 0.821 & 0.663 & 0.606 & 0.565 & \textcolor{red}{\textbf{0.262}} & 1.075 & 0.727 & 0.591 & 0.586 & 0.564 & 0.544 & 0.584 & 0.550 \\
 & 36 & \textcolor{red}{\textbf{0.693}} & \textcolor{red}{\textbf{0.616}} & 1.269 & 0.776 & 0.865 & 0.710 & 1.000 & 0.720 & 0.969 & \textcolor{blue}{\underline{0.652}} & 1.232 & 0.859 & 0.983 & 0.735 & 0.889 & 0.683 & 1.411 & 0.897 & 1.110 & 0.766 & \textcolor{blue}{\underline{0.836}} & 0.667 & 0.920 & 0.690 \\
 & 48 & \textcolor{red}{\textbf{0.936}} & \textcolor{red}{\textbf{0.700}} & 1.585 & 0.870 & 1.214 & 0.815 & 1.244 & 0.812 & 1.582 & 0.805 & 1.221 & 0.848 & 1.298 & 0.837 & 1.340 & 0.814 & 1.289 & 0.863 & \textcolor{blue}{\underline{1.034}} & 0.790 & 1.195 & \textcolor{blue}{\underline{0.788}} & 1.355 & 0.810 \\
 & 60 & \textcolor{red}{\textbf{1.089}} & \textcolor{blue}{\underline{0.814}} & 1.579 & 0.862 & \textcolor{blue}{\underline{1.115}} & \textcolor{red}{\textbf{0.795}} & 1.634 & 0.908 & 1.613 & 0.827 & 1.123 & 0.818 & 1.317 & 0.856 & 1.359 & 0.824 & 1.158 & 0.829 & 1.191 & 0.829 & 1.425 & 0.850 & 1.568 & 0.876 \\
 & Avg & \textcolor{red}{\textbf{0.788}} & \textcolor{blue}{\underline{0.652}} & 1.278 & 0.779 & \textcolor{blue}{\underline{0.944}} & 0.718 & 1.131 & 0.755 & 1.166 & 0.693 & 1.167 & 0.837 & 1.065 & 0.758 & 1.038 & \textcolor{red}{\textbf{0.646}} & 1.233 & 0.829 & 0.982 & 0.743 & 1.005 & 0.712 & 1.107 & 0.731 \\
 
\midrule
\multirow[c]{5}{*}{\rotatebox{90}{PEMS08$*$}}
 & 12 & \textcolor{red}{\textbf{0.079}} & \textcolor{red}{\textbf{0.179}} & \textcolor{blue}{\underline{0.081}} & \textcolor{blue}{\underline{0.184}} & 0.082 & 0.185 & 0.089 & 0.197 & 0.092 & 0.194 & 0.111 & 0.221 & 0.106 & 0.215 & 0.109 & 0.210 & 0.097 & 0.208 & 0.094 & 0.204 & 0.083 & 0.187 & 0.108 & 0.222 \\
 & 24 & \textcolor{red}{\textbf{0.100}} & \textcolor{red}{\textbf{0.200}} & 0.111 & 0.211 & \textcolor{blue}{\underline{0.106}} & \textcolor{blue}{\underline{0.208}} & 0.147 & 0.211 & 0.142 & 0.242 & 0.193 & 0.296 & 0.181 & 0.286 & 0.153 & 0.251 & 0.157 & 0.268 & 0.124 & 0.240 & 0.123 & 0.226 & 0.175 & 0.287 \\
 & 48 & \textcolor{red}{\textbf{0.145}} & \textcolor{red}{\textbf{0.239}} & 0.172 & 0.261 & \textcolor{blue}{\underline{0.165}} & \textcolor{blue}{\underline{0.258}} & 0.179 & 0.304 & 0.261 & 0.328 & 0.412 & 0.446 & 0.372 & 0.420 & 0.222 & 0.308 & 0.287 & 0.372 & 0.167 & 0.279 & 0.215 & 0.305 & 0.342 & 0.405 \\
 & 96 & \textcolor{red}{\textbf{0.229}} & \textcolor{blue}{\underline{0.285}} & 0.285 & 0.334 & 0.252 & 0.301 & 0.338 & 0.356 & 0.488 & 0.436 & 0.322 & 0.312 & 0.785 & 0.610 & 0.312 & 0.289 & 0.335 & 0.314 & 0.272 & 0.368 & \textcolor{blue}{\underline{0.240}} & \textcolor{red}{\textbf{0.269}} & 0.263 & 0.295 \\
 & Avg & \textcolor{red}{\textbf{0.138}} & \textcolor{red}{\textbf{0.226}} & 0.162 & 0.247 & \textcolor{blue}{\underline{0.151}} & \textcolor{blue}{\underline{0.238}} & 0.188 & 0.267 & 0.246 & 0.300 & 0.260 & 0.319 & 0.361 & 0.383 & 0.199 & 0.264 & 0.219 & 0.290 & 0.164 & 0.273 & 0.165 & 0.247 & 0.222 & 0.302 \\
 
\midrule
 \multicolumn{2}{c|}{$1^{st}$ Count} & \textbf{37} & \textbf{18} & \textbf{1} & \textbf{8} & 0 & \textbf{1} & 0 & \textbf{6} & \textbf{2} & \textbf{2} & 0 & 0 & 0 & \textbf{3} & 0 & \textbf{1} & 0 & 0 & 0 & 0 & 0 & \textbf{1} & 0 & 0 \\
\bottomrule
\end{tabular}}
\end{table*}

\subsection{Main Results}
Table \ref{tab:main_results} and Table \ref{tab:delay-methods} summarize the forecasting results of SpadeTS and baselines. 
\textcolor{red}{\textbf{Red bold}} and \textcolor{blue}{\underline{blue underlined}} values denote the best and second-best performance, respectively. Although some values appear identical after being rounded to three decimal places for presentation, their rankings are determined using the original values at four-decimal precision. 
Results marked with $*$ were reproduced under our experimental settings using the official implementations released by the original authors, whereas unmarked results are taken from the corresponding papers. 
From these results, we observe the following:
(1) SpadeTS achieves the best performance in 37/40 cases and reduces MSE by 10.44\% on average compared with the strongest baseline (SEER). Moreover, as summarized in Table~\ref{tab:delay-methods}, SpadeTS also outperforms existing delay modeling methods in most cases. These results demonstrate the effectiveness of explicitly incorporating stable structural patterns, i.e., propagation paths and periodicity, for modeling delays. (2) SpadeTS shows clear advantages on datasets with strong periodicity or propagation effects. For example, ETT, Weather, and Electricity exhibit pronounced daily or weekly cycles, while PEMS08 and ILI involve delayed propagation across sensors and populations. (3) SpadeTS also performs strongly on Exchange; at $H=336$, its MSE is 0.248 compared with 0.310 for the best baseline.

\begin{table}[htb]
\centering
\caption{Comparison with delay modeling baselines.}
\label{tab:delay-methods}
\resizebox{0.8 \columnwidth}{!}{
\begin{tabular}{c|c|cc|cc|cc|cc}
\toprule
\multicolumn{2}{c|}{Models} & \multicolumn{2}{c|}{SpadeTS (Ours)} & \multicolumn{2}{c|}{MillGNN (2025)} & \multicolumn{2}{c|}{LIFT$^*$ (2024)} & \multicolumn{2}{c}{VCFormer (2024)} \\
\midrule
\multicolumn{2}{c|}{Metrics} & MSE & MAE & MSE & MAE & MSE & MAE & MSE & MAE \\ \midrule
 & 96 & \textcolor{red}{\textbf{0.277}} & \textcolor{red}{\textbf{0.330}} & \textcolor{blue}{\underline{0.292}} & \textcolor{blue}{\underline{0.340}} & 0.292 & 0.341 & 0.292 & 0.344 \\
 & 192 & \textcolor{red}{\textbf{0.348}} & \textcolor{red}{\textbf{0.378}} & \textcolor{blue}{\underline{0.375}} & \textcolor{blue}{\underline{0.390}} & 0.378 & 0.392 & 0.377 & 0.396 \\
 & 336 & \textcolor{red}{\textbf{0.391}} & \textcolor{red}{\textbf{0.412}} & \textcolor{blue}{\underline{0.400}} & \textcolor{blue}{\underline{0.424}} & 0.418 & 0.427 & 0.417 & 0.430 \\
\multirow[c]{-4}{*}{\rotatebox{90}{ETTh2}} & 720 & \textcolor{red}{\textbf{0.406}} & \textcolor{red}{\textbf{0.431}} & 0.427 & \textcolor{blue}{\underline{0.441}} & \textcolor{blue}{\underline{0.423}} & 0.441 & 0.423 & 0.443 \\ \midrule
 & 96 & \textcolor{red}{\textbf{0.165}} & \textcolor{red}{\textbf{0.244}} & 0.175 & 0.257 & \textcolor{blue}{\underline{0.170}} & \textcolor{blue}{\underline{0.256}} & 0.180 & 0.266 \\
 & 192 & \textcolor{red}{\textbf{0.229}} & \textcolor{red}{\textbf{0.288}} & \textcolor{blue}{\underline{0.233}} & \textcolor{blue}{\underline{0.296}} & 0.247 & 0.303 & 0.245 & 0.306 \\
 & 336 & \textcolor{red}{\textbf{0.288}} & \textcolor{red}{\textbf{0.330}} & \textcolor{blue}{\underline{0.291}} & \textcolor{blue}{\underline{0.334}} & 0.309 & 0.343 & 0.307 & 0.345 \\
\multirow[c]{-4}{*}{\rotatebox{90}{ETTm2}} & 720 & \textcolor{red}{\textbf{0.388}} & \textcolor{red}{\textbf{0.388}} & \textcolor{blue}{\underline{0.389}} & \textcolor{blue}{\underline{0.390}} & 0.411 & 0.403 & 0.406 & 0.402 \\ \midrule
 & 96 & \textcolor{red}{\textbf{0.079}} & \textcolor{red}{\textbf{0.196}} & 0.083 & 0.207 & \textcolor{blue}{\underline{0.081}} & \textcolor{blue}{\underline{0.198}} & 0.085 & 0.205 \\
 & 192 & \textcolor{red}{\textbf{0.157}} & \textcolor{red}{\textbf{0.283}} & \textcolor{blue}{\underline{0.169}} & \textcolor{blue}{\underline{0.290}} & 0.174 & 0.297 & 0.176 & 0.299 \\
 & 336 & \textcolor{red}{\textbf{0.248}} & \textcolor{red}{\textbf{0.367}} & \textcolor{blue}{\underline{0.317}} & \textcolor{blue}{\underline{0.402}} & 0.322 & 0.409 & 0.328 & 0.415 \\
\multirow[c]{-4}{*}{\rotatebox{90}{Exchange}} & 720 & \textcolor{red}{\textbf{0.749}} & \textcolor{blue}{\underline{0.684}} & \textcolor{blue}{\underline{0.811}} & \textcolor{red}{\textbf{0.671}} & 0.830 & 0.686 & 0.830 & 0.688 \\ \midrule
 & 96 & \textcolor{blue}{\underline{0.138}} & \textcolor{red}{\textbf{0.228}} & \textcolor{red}{\textbf{0.136}} & \textcolor{blue}{\underline{0.238}} & 0.160 & 0.250 & 0.150 & 0.242 \\
 & 192 & \textcolor{red}{\textbf{0.152}} & \textcolor{blue}{\underline{0.242}} & 0.152 & \textcolor{red}{\textbf{0.241}} & 0.183 & 0.267 & \textcolor{blue}{\underline{0.167}} & 0.255 \\
 & 336 & \textcolor{red}{\textbf{0.168}} & \textcolor{red}{\textbf{0.260}} & \textcolor{blue}{\underline{0.169}} & 0.272 & 0.200 & 0.284 & 0.182 & \textcolor{blue}{\underline{0.270}} \\
\multirow[c]{-4}{*}{\rotatebox{90}{Electricity}} & 720 & \textcolor{red}{\textbf{0.198}} & \textcolor{red}{\textbf{0.286}} & 0.223 & \textcolor{blue}{\underline{0.298}} & 0.230 & 0.310 & \textcolor{blue}{\underline{0.221}} & 0.302 \\
\bottomrule
\end{tabular}}
\end{table}

\subsection{Detailed Analysis}
\subsubsection{Ablation Studies}
We conduct ablation studies on ETTh2, Weather, and Exchange to evaluate key components: 
(i) w/o Periodic, removing the Periodic Delay Bias; 
(ii) w/o PDG, removing the Propagation Delay Graph; 
(iii) w/o Group, removing variable grouping; and (iv) \textit{Fixed Phase}, replacing the learnable phase embedding with fixed sinusoidal encoding. Table~\ref{tab:ablation} reports the MSE and MAE averaged over all forecasting horizons. 
The ablation results show that removing or replacing each component degrades performance, confirming the effectiveness of the proposed designs. On ETTh2, which exhibits pronounced periodicity, removing the Periodic Delay Bias causes a clear performance decline, confirming the value of periodic priors. In contrast, on Exchange, where periodic cues are weaker, removing the Propagation Delay Graph results in the largest degradation, indicating the greater importance of delayed cross-variable dependencies in the absence of strong periodic patterns. The results also validate the associated design choices. Disabling grouping reduces performance, supporting its role in filtering noisy variable pairs and refining graph topology, while replacing the learned phase representations with fixed sinusoidal encodings leads to inferior results, highlighting the benefit of data-adaptive phase modeling.

\begin{table}
\centering
\small
\caption{Results of the ablation study.}
\label{tab:ablation}
\setlength{\tabcolsep}{3pt}
\resizebox{1\columnwidth}{!}{
\begin{tabular}{l|cc|cc|cc|cc|cc}
\toprule
\multicolumn{1}{c|}{\textbf{Model}} & \multicolumn{2}{c|}{\textbf{SpadeTS}} & \multicolumn{2}{c|}{\textbf{w/o Periodic}} & \multicolumn{2}{c|}{\textbf{w/o PDG}} & \multicolumn{2}{c|}{\textbf{w/o Group}} & \multicolumn{2}{c}{\textbf{Fixed Phase}} \\
\midrule
\multicolumn{1}{c|}{Metrics} & MSE & MAE & MSE & MAE & MSE & MAE & MSE & MAE & MSE & MAE \\
\midrule
ETTh2 & \textbf{0.355} & \textbf{0.388} & 0.366 & 0.392 & 0.363 & 0.391 & 0.366 & 0.395 & 0.365 & 0.390 \\
\midrule
Weather & \textbf{0.223} & \textbf{0.256} & 0.225 & 0.258 & 0.224 & 0.257 & 0.225 & 0.259 & 0.224 & 0.258 \\
\midrule
Exchange & \textbf{0.308} & \textbf{0.382} & 0.387 & 0.416 & 0.391 & 0.418 & 0.378 & 0.412 & 0.387 & 0.416 \\
\bottomrule
\end{tabular}}
\end{table}

\subsubsection{Parameter Sensitivity}
\begin{figure}[t]
\centering
\includegraphics[width=\linewidth]{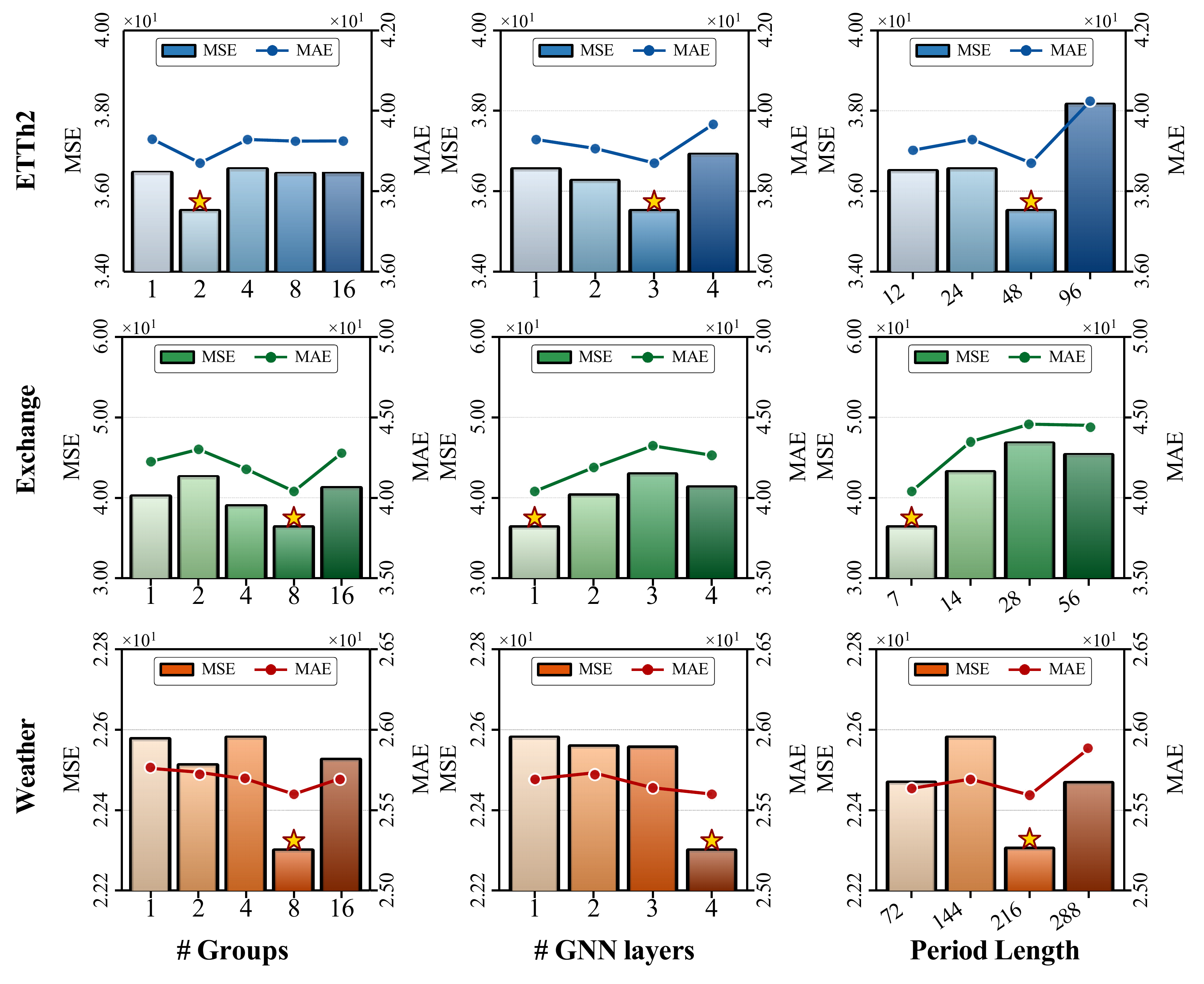}
\caption{Results of hyperparameter sensitivity. Each panel reports the average MSE (bars) and MAE (lines) over the four horizons, with the best configuration marked by a star.}
\label{fig:sens3ds}
\end{figure}

We conduct hyperparameter sensitivity analysis on ETTh2, Exchange, and Weather by varying \textbf{the number of groups}, \textbf{the number of propagation layers}, and \textbf{the period length}, as shown in Figure~\ref{fig:sens3ds}. SpadeTS is relatively stable to the number of groups and propagation layers, as soft grouping and top-$K$ delay selection constrain the graph to dominant propagation patterns. In contrast, the period length has a larger impact, as it directly affects phase alignment during tokenization. An inappropriate period may mix observations from different phases and weaken the periodic delay bias. 
We further analyze the sensitivity to \textbf{look-back length} and \textbf{forecasting horizon} on ETT and PEMS08, comparing SpadeTS with SOTA methods such as SEER and XLinear. We vary $T\in\{96,192,336,720\}$ under short-horizon ($H=96$) and long-horizon ($H=720$) settings. SpadeTS consistently achieves the best performance, demonstrating its superiority. Longer look-back windows are beneficial in most cases, as additional historical periods provide useful phase-aligned evidence for delay modeling.

\begin{figure}[t]
\centering
\includegraphics[width=0.9 \linewidth]{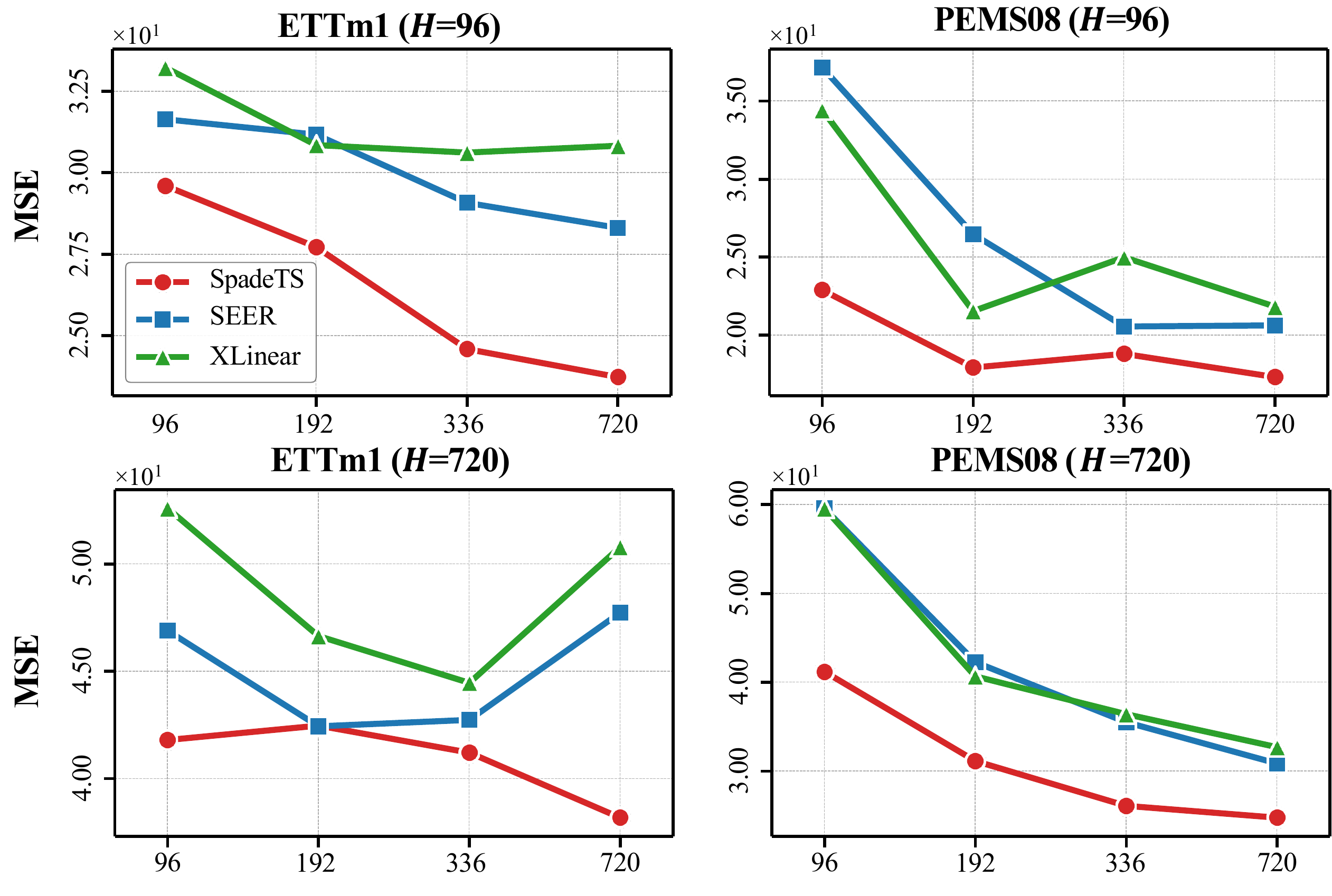}
\caption{Results of the sensitivity of look-back window and forecasting horizons.}
\label{fig:lookback}
\end{figure}

\subsubsection{Efficiency Analysis}
We compare SpadeTS with SOTA baselines in terms of training time (ms/iter), peak GPU memory (GB), and forecasting accuracy (MSE) on Weather with $21$ variables, $T=288$ look-back length, and $H=96$ horizon. 
As shown in Table~\ref{tab:efficiency}, SpadeTS achieves a favorable trade-off between efficiency and performance. 
Since modeling delay effects requires capturing dependencies across both variables and time steps, the delay graph in SpadeTS incurs relatively high peak GPU memory usage. SpadeTS achieves the lowest MSE while remaining faster than most compared models, such as SEER.
These results show that the delay-aware design improves accuracy without introducing prohibitive computational overhead.

\begin{table}[t]
\centering
\caption{Results of Efficiency on Weather.}
\label{tab:efficiency}
\resizebox{\columnwidth}{!}{
\begin{tabular}{cccccccc}
\toprule
& SpadeTS & SEER & TimeMosaic & FilterTS & MSGNet & iTransformer  \\
& Ours & ICML 2026 & AAAI 2026 & AAAI 2025 & AAAI 2024 & ICLR 2024 \\
\midrule
Time & 26.24 & 49.45 & 27.74 & \textbf{6.88} & 1336.95 & 7.25 \\
GPU Mem. & 5.651 & 3.191 & 1.879 & \textbf{0.033} & 2.329 & 0.105  \\
MSE & \textbf{0.145} & 0.1499 & 0.1507 & 0.1710 & 0.1591 & 0.1577 \\
\bottomrule
\end{tabular}}
\end{table}

\begin{figure}
\centering
\includegraphics[width=0.8 \linewidth]{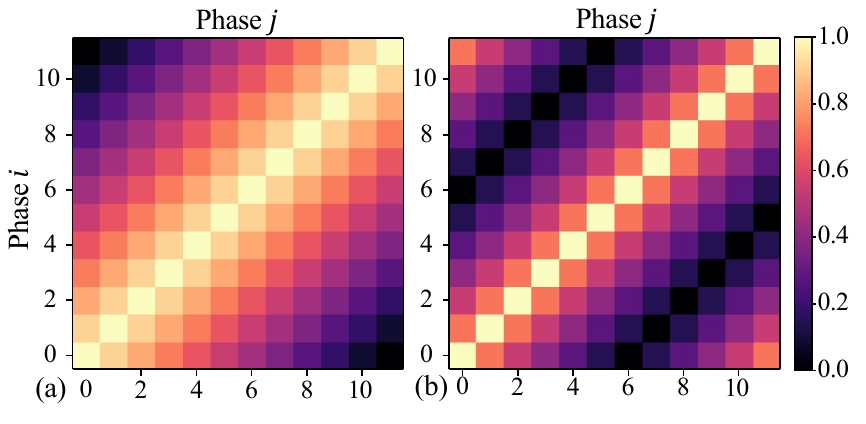}
\caption{Attention bias visualization on PEMS08.}
\label{fig:alibi_vs_delay}
\end{figure}

\subsubsection{Visualization}
Figure~\ref{fig:alibi_vs_delay} compares ALiBi \cite{alibi} and the Periodic Delay Bias on the same phase grid of PEMS08. As shown in panel~(a), ALiBi organizes attention according to linear positional separation. Its bias changes monotonically away from the main diagonal, causing distant positions to receive progressively lower attention priors. This pattern reflects the temporal proximity of a linear sequence. In contrast, the Periodic Delay Bias in panel~(b) operates over a cyclic phase space. It preserves the continuity between the beginning and end of a period and assigns structured attention priors to phase offsets that recur across cycles. The resulting pattern therefore simultaneously captures local temporal proximity and characteristic periodic delays.

\section{Conclusions and Future Work}
We introduced SpadeTS, which estimates delays from stable intra-variable periodicity and inter-variable propagation patterns, rather than relying purely on instantaneous per-step representations. It combines a Propagation Delay Graph for modeling cross-variable propagation paths with excitatory and inhibitory delay potentials and a Periodic Delay Bias for capturing intra-variable periodic delays. SpadeTS achieves strong performance across 10 datasets. Future work will address shifting periodicity and non-periodic or regime-switching scenarios by relaxing the periodicity assumption and adapting propagation paths to structural changes.

\bibliography{aaai2027}

\end{document}